\documentclass[a4paper,fleqn]{cas-dc}

\usepackage[numbers,square,sort&compress]{natbib}

\def\tsc#1{\csdef{#1}{\textsc{\lowercase{#1}}\xspace}}
\tsc{WGM}
\tsc{QE}

\usepackage{algorithm}
\usepackage{algpseudocode}
\algrenewcommand\algorithmicrequire{\textbf{Input:}}
\algrenewcommand\algorithmicensure{\textbf{Output:}}
\algnewcommand{\Config}{\item[\textbf{Configuration:}]}

\expandafter\def\csname __first_footerline:\endcsname{\mbox{}}

\begin{document}
\let\WriteBookmarks\relax
\def\floatpagepagefraction{1}
\def\textpagefraction{.001}

\shorttitle{}    

\shortauthors{}  

\title [mode = title] {LARGE-TRE: Robot Task Planning with Behavior Trees through Large Language Model Fine-Tuning and Genetic Programming}



%

\author[1]{Azizjon Kobilov} 
\ead{a.kobilov.1@research.gla.ac.uk}


\author[1]{Peizhuo Yu}
\ead{2831853Y@student.gla.ac.uk}

\author[1]{Jianglin Lan}
\cormark[1]
\ead{jianglin.lan@glasgow.ac.uk}



\affiliation[1]{organization={James Watt School of Engineering},
            addressline={University of Glasgow}, 
            city={Glasgow},
            postcode={G12 8QQ}, 
            country={United Kingdom}}







\cortext[1]{Corresponding author}


\fntext[1]{This research was supported by a doctoral scholarship from
"El-Yurt Umidi" Foundation.}


\begin{abstract}
Autonomous robots operating in unpredictable environments need to generate effective task plans quickly. However, automatically producing high-quality plans for complex tasks remains challenging. This paper presents LARGE-TRE, a framework that combines a large language model (LLM) and genetic programming (GP) to generate behavior tree (BT)–based robot task plans from natural-language instructions and improve planning performance through fine-tuning. The framework integrates and automates task-plan generation, evaluation, refinement, collection of high-fitness task plans, and LLM fine-tuning for subsequent tasks. LARGE-TRE is evaluated on simulated mobile manipulation tasks of increasing complexity and compared with baseline methods. The results show that LARGE-TRE generates higher-fitness task plans within seconds, whereas the baseline methods require up to several hundred seconds. Fine-tuning the LLM enables the framework to generalize to more complex, unseen scenarios and to perform reliably under various uncertain conditions. A task plan generated by LARGE-TRE is successfully executed in a physics-based simulation, completing the assigned task.
\end{abstract}



\begin{keywords}
 Robot task planning \sep Behavior tree \sep Large language model \sep Genetic programming \sep Supervised fine-tuning \sep Mobile manipulation 
\end{keywords}

\maketitle

\thispagestyle{cas}

\section{Introduction}\label{}

Autonomous systems, such as robots and drones, have become increasingly capable and offer substantial potential benefits to society. However, operating in human environments, such as homes, offices, and hospitals, requires these systems to perform tasks accurately and adapt to unpredictable changes in real time. These requirements highlight the need for efficient, automated task planning methods that enable autonomous systems to operate reliably in changing environments.

Behavior trees (BTs) provide a modular, flexible, and reusable architecture
for organizing and executing tasks in autonomous systems~\cite{c1,c2}.
Various methods have been proposed to generate BTs automatically, including
reinforcement learning~\cite{c3}, learning from human
demonstrations~\cite{c4,c5}, and genetic programming
(GP)~\cite{c6,c7,c8,c9}. More recently, the use of large language models
(LLMs) to generate BTs has attracted growing interest in robotics and
artificial intelligence research~\cite{c7,c8,c9,c31,c32,c33,c34,c35,c36,c37,c38,c39,c40,c41,c42,c43,c44}.

In this work, we propose LARGE-TRE, which stands for \textbf{LAR}ge
Language Model and \textbf{GE}netic Programming-based Behavior
\textbf{TRE}e Generation. LARGE-TRE extends our previous method~\cite{c7}
by automatically generating a dataset of high-fitness BTs and using it
to fine-tune the underlying LLM. The framework first uses the integrated
LLM--GP approach~\cite{c7} to generate task plans for a given environment.
The resulting BTs are then used to fine-tune the LLM to improve subsequent
task-plan generation.

The main contributions of this work are as follows:
\begin{itemize}
      \item We propose LARGE-TRE, a framework that integrates an LLM and GP for BT-based robot task planning. The LLM generates candidate task plans, the GP refines them when required, and the resulting high-fitness task plans are used to fine-tune the LLM to improve subsequent task-plan generation.

          \item We develop an automated process that collects high-fitness BT task plans and compiles them into a fine-tuning dataset, reducing the need for manual data collection.

    \item We demonstrate that LARGE-TRE can rapidly generate high-fitness BT task plans for complex, previously unseen scenarios.

          \item We evaluate the efficiency, task-plan quality, and robustness of LARGE-TRE through simulations involving stochastic action failures, irrelevant action nodes, and risky navigation conditions. We also evaluate the execution of selected task plans in a physics-based simulation.
\end{itemize}






The remainder of this paper is organized as follows. Section~\ref{sec:background} provides background on BTs and reviews related approaches to their generation. Section~\ref{sec:method} presents the LARGE-TRE framework. Section~\ref{sec:experiments} provide the experimental results. Section~\ref{sec:discussion} discusses the key findings. Section~\ref{sec:conclusion} concludes the paper and outlines directions for future research.

\section{Background and Related Work }\label{sec:background}

\subsection{Behavior Trees}
\label{sec:bt-planning}

\begin{figure}
    \centering
    \includegraphics[width=0.65\linewidth]{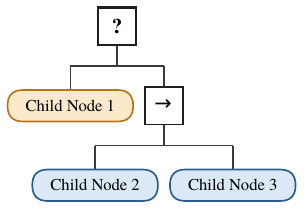}
    \caption{Example structure of behavior tree.}
    \label{fig:sample-bt}
\end{figure}

A BT is a hierarchical control structure for
coordinating task execution in autonomous agents, including robots
and autonomous vehicles~\cite{c9}. Its nodes are organized through
parent--child relationships, with the root at the top of the
hierarchy, internal nodes governing control flow, and leaf nodes
representing actions or conditions~\cite{c1,c2}.
Figure~\ref{fig:sample-bt} illustrates a simple BT comprising
a Fallback node at the root, a Sequence node, and three leaf
nodes. More complex tasks can be represented by extending this
structure with additional nodes or subtrees, depending on the
task requirements and the desired level of abstraction.

BT execution is driven by activation signals called \emph{ticks},
which are issued to the root and propagated to its descendants
according to the semantics of the control nodes. When ticked,
an action node executes its associated action and returns one
of three statuses: \emph{Success}, \emph{Failure}, or
\emph{Running}, indicating whether execution has succeeded,
failed, or remains in progress, respectively. A condition node
evaluates a specified condition and returns \emph{Success} if
the condition is satisfied and \emph{Failure} otherwise.
The returned statuses determine the subsequent execution flow.

Common control nodes include \emph{Sequence}, \emph{Fallback}, and \emph{Parallel}
nodes. A \emph{Sequence} node ticks its children from left to right,
proceeding to the next child only if the current child returns
\emph{Success}. It returns \emph{Success} if all children
succeed and otherwise returns the status of the first child
that fails or remains running. In contrast, a \emph{Fallback} node
proceeds to the next child only if the current child returns
\emph{Failure}. It returns \emph{Failure} if all children fail
and otherwise returns the status of the first child that
succeeds or remains running. A \emph{Parallel} node enables concurrent
execution of its children and returns \emph{Success} when
the number of successful children reaches a predefined
threshold.
These complementary control-flow mechanisms enable BTs to
represent sequential task execution, alternative execution
strategies, and concurrent activities within a unified,
modular structure.

\subsection{Behavior Trees for Robot Task Planning} 
The modularity, flexibility, and efficiency of BTs have attracted considerable research attention in robot task planning. In~\cite{c11}, an adaptive BT framework enables a robot to safely monitor and manipulate
a needle valve by switching between predefined manipulation strategies based on execution feedback. The researchers in~\cite{c12} develop a framework that allows users to define tasks for heterogeneous robot teams using BTs. Individual BT tasks are then assigned dynamically to suitable robots at runtime. A layered BT architecture is presented in~\cite{c13} to improve task planning and responsiveness in human--robot collaborative assembly. The reported results show faster and safer robot responses in critical situations. The work~\cite{c14} proposes a BT-based hierarchical framework for collaborative task planning among multiple satellites, combining variable neighbourhood search and backtracking
search algorithms for task allocation. This method improves planning efficiency and task completion compared with a finite-state-machine approach.

The authors of~\cite{c15} propose using BT models to support risk assessment in cyber-physical production systems. They argue that these models could help practitioners identify potential failure points early
in robotic mission development. Another study~\cite{c16} combines BTs with reinforcement learning and control barrier functions to handle complex tasks by dividing them into smaller subtasks and learning
constrained controllers for each subtask. The results show that this combination reduced reinforcement learning training time and improved task execution efficiency.

\subsection{Genetic Programming}
\label{}

GP is an optimization method inspired by the process of natural evolution \cite{c17}. It maintains a population of candidate programs that is gradually improved over a series of generations~\cite{c6,c17,c18,c19}. At each generation, new candidate programs are created by applying genetic operators, mainly crossover and mutation. Crossover exchanges randomly chosen segments between two parent programs to create offspring, whereas mutation introduces a random change to a single part of an existing program. The quality of each program is assessed with a predefined fitness function, which indicates how closely the program satisfies the given requirements. Programs with higher fitness generally have a greater chance of selection for reproduction. The evolutionary process is repeated until a program achieves an acceptable fitness value or a termination condition is reached, such as a maximum number of generations.

\subsection{Large Language Models}
\label{}


LLMs are artificial intelligence models designed to understand and generate natural language, and they are commonly used for tasks such as text generation, translation, and summarization. Through training on very large text corpora, LLMs become highly capable text generators and also develop capabilities that were not directly targeted during training. These capabilities, often referred to as emergent abilities, include complex reasoning, planning, decision-making, following instructions, and learning in-context~\cite{c20,c21,c22,c23,c24}. Previous studies attribute their emergence mainly to the growth in model size and to the increasing scale and diversity of training data~\cite{c20,c21,c22,c23,c24}. A wide range of LLMs is now publicly accessible, including GPT \cite{c25}, Claude \cite{c26}, Gemini \cite{c27}, Qwen \cite{c28}, LLaMA \cite{c29}, and DeepSeek \cite{c30}, and these models are widely applied in academic and industrial research.

\subsection{BT Generation using LLMs and GP}
\label{}

Recent advances in LLMs have attracted increasing research attention to their use in robotics~\cite{c20,c31}. Several studies have explored LLMs for robot control, particularly for generating BT-based control
policies~\cite{c10}. The authors of~\cite{c32} propose an LLM-based approach to BT generation that incorporates a failure interpreter module to adjust generated BTs in response to unexpected changes in the environment. In~\cite{c33}, BTGenBot-2 is introduced to generate ROS~2-compatible BTs from natural language task descriptions using a lightweight, open-source language model. The framework is supported by a synthetic BT dataset and a benchmark for evaluating LLM-based BT generation.

A verbal reinforcement learning framework is developed in~\cite{c34},
in which BTs are continuously refined by an LLM, while task-plan execution
is observed and analysed by a vision-language model (VLM). Although this
actor--critic structure supports feedback-driven BT refinement, using
separate LLM and VLM components may increase computational cost and system
complexity in practical robotic deployments. In~\cite{c35}, the researchers
develop BETR-GUI, a graphical user interface for developing BTs that
integrates LLMs, GP, and Bayesian optimization to help
users generate and refine robot task plans. The authors of~\cite{c36}
propose a framework for autonomous vehicles that combines an LLM with a
VLM. In this framework, the VLM analyses driving scenes, and recovery BTs
are generated and adapted when the baseline navigation BT fails.

A hierarchical planning architecture for generating long-horizon task plans
for heterogeneous robot teams is developed in~\cite{c37}. The authors
of~\cite{c38} use an LLM to interpret natural language user commands and
execute robot behaviours through a predefined BT-based control architecture.

An LLM-based workflow for generating BT task plans for multiple construction
machines is proposed in~\cite{c39}. It combines high-level task planning
with parameters stored in a database and synchronisation flags to support
safe cooperative operation. Similarly, \cite{c40} presents an LLM-based BT
generation technique for task planning in heterogeneous teams of unmanned
aerial and ground vehicles. In that work, the LLM is used to generate an
initial BT and refine it before execution. However, the framework remains
dependent on the LLM's reasoning quality and was evaluated primarily in
simulation. In~\cite{c41}, an LLM-based framework is developed for
heterogeneous multi-robot systems, in which the LLM generates initial BTs
and dynamically updates them during execution by detecting and resolving
node failures.

The authors of~\cite{c42} propose fine-tuning lightweight VLMs to generate BTs from visual observations and natural language task
instructions. A GPT-5-mini teacher model is used to construct the
structured BT training dataset. However, the approach relies on
teacher-generated data and is evaluated mainly through symbolic simulation,
providing limited evidence of its robustness in physics-based robotic
simulations. In~\cite{c43}, a VLM-based Real2Sim framework is proposed
that generates BTs to guide robot interactions for estimating missing
physical parameters. However, the method assumes that object poses are
known and has been evaluated only in limited tabletop scenarios. The
authors of~\cite{c44} propose a zero-knowledge task-planning approach
that uses an LLM to generate and refine BTs from natural language
instructions and visual observations without task-specific prior knowledge.
The authors of~\cite{c45} employ an LLM as a task planner for robots
operating industrial machines. Machine operating manuals are provided as
input to guide the LLM in generating BTs for the required tasks.

Several studies have proposed generating BT-based robot task plans by
integrating LLMs with GP~\cite{c7,c8,c9}. In our previous work~\cite{c7},
an LLM is integrated with GP for automatic BT task-plan generation. A
multimodal LLM is used to extract information from an image of the
robot's environment and generate an initial population of BTs, which is
then evolved by GP. The approach also includes fitness-based filtering of
the LLM-generated BTs to accelerate GP convergence. The authors
of~\cite{c8} similarly combine an LLM with GP, using system-prompted LLM
assistants to interpret task descriptions and generate the initial BT
population for subsequent GP refinement. Although these approaches
accelerate convergence, their efficiency still depends on the quality of
the initial BTs and the extent of the subsequent evolutionary search.

\begin{figure*}[pos=t]
    \centering
    \includegraphics[width=\textwidth]{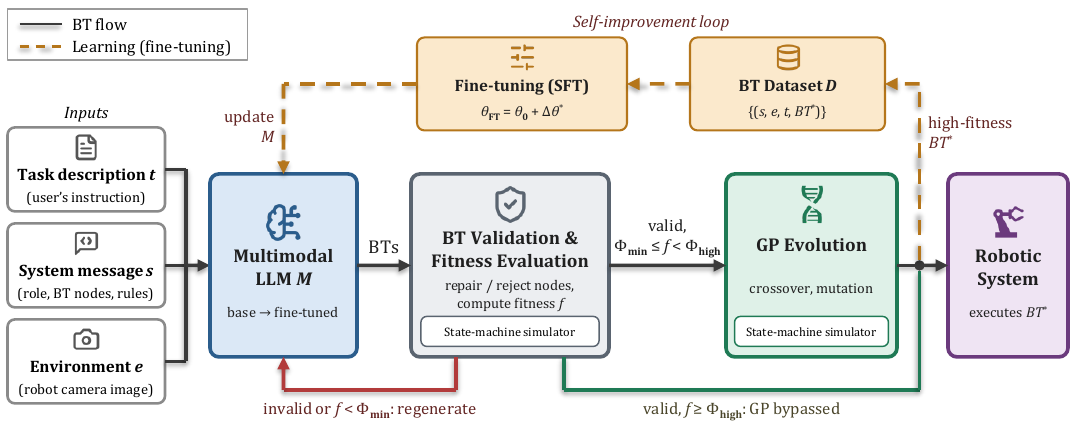}
    \vspace{-2em}
    \caption{LARGE-TRE methodology framework.}
    \label{fig:large-tre-framework}
\end{figure*}

The work~\cite{c9} proposes using an LLM to supervise the GP
process. At each generation, the LLM analyses the fitness and diversity
of the BT population, adjusts the mutation rate, and introduces targeted
BT structures to address under-represented behaviours. This approach
increased behavioural diversity and accelerated convergence with moderate
computational overhead. However, it requires repeated LLM calls throughout
the evolutionary process, which may increase computational costs as task
complexity grows.

Although these studies advanced BT generation using LLMs and GP, their
primary focus was on improving the efficiency of the evolutionary search.
They did not explore adapting the underlying LLM using the knowledge
gained during the search. Moreover, their performance on more complex
task scenarios, which is important for real-world task planning, has not
been sufficiently examined. This work addresses these issues with a framework
that collects high-fitness BTs as a dataset and transfers this knowledge
to the LLM through supervised fine-tuning. The framework aims to reduce
reliance on GP-based evolutionary search and improve task-planning
performance in more complex scenarios.

\section{Methodology}\label{sec:method}

\subsection{Framework Overview}
\label{}

The overall architecture of the proposed LARGE-TRE framework is presented in Figure 2. In its initial stage, the framework employs an integrated LLM and GP approach \cite{c7}, referred to as LM-GP in this paper. 

The process begins with three inputs: a system message, environment information, and a task description. The system message and task description are provided as natural language text. The environment information is obtained from an image captured by the robot’s camera and converted into a textual description. The system message defines the LLM’s role, specifies the available BT node functions, and outlines the constraints and requirements for BT generation. The task description provides a concise instruction from a human to the robot, such as ``Take the cube to that table.'' Using these three inputs, the multimodal LLM generates the required BTs.

The LLM may generate erroneous or nonsensical BTs due to hallucinations. To prevent these outputs from propagating through the framework, the BT Validation unit checks each BT generated by the LLM. If irrelevant nodes or incorrect symbols are detected, only the affected parts are corrected or removed, preserving the original structure and content as much as possible. This approach can improve the efficiency of LLM usage because correcting or removing only the invalid parts of a BT requires less time and computational cost than asking the LLM to regenerate the entire BT. However, if a BT does not conform to the required format as a whole, the LLM may be prompted to regenerate the entire BT in the required format.

Following validation, the framework evaluates each BT in the Fitness Evaluation unit using a predefined fitness function. Each BT task plan is executed in a state-machine simulator, where its performance is assessed through numerical simulation. BTs with acceptable fitness that falls below the desired high-fitness level \((\Phi_{\min} \leq f < \Phi_{\mathrm{high}})\) are passed to the GP Evolution unit for further improvement. If a BT is valid and achieves the desired high fitness \((f \geq \Phi_{\mathrm{high}})\), it can be applied to robot task execution. In contrast, if its fitness falls below the minimum acceptable level \((f < \Phi_{\min})\), the framework requests the LLM to generate a new BT with the aim of achieving acceptable fitness. 

In some cases, the LLM may generate BTs with very low fitness for a given task. These BTs may increase the computational effort required by the GP Evolution unit to obtain high-quality solutions. To limit this burden, only BTs that meet the minimum acceptable fitness threshold \((\Phi_{\min})\) are considered for GP evolution. This threshold can be set by the user according to the task’s performance requirements. Selecting an appropriate threshold is therefore important for balancing the computational workload between the LLM and the GP Evolution unit.

The GP Evolution unit uses the eligible BTs as its initial population and evolves them through mutation and crossover. The resulting BTs are repeatedly tested and evaluated in the state-machine simulator. The process continues until the desired high-fitness BT is obtained \((f \geq \Phi_{\mathrm{high}})\)  or the maximum number of generations is reached. If the selected BT meets the high-fitness threshold, it is deployed on the robotic system to execute the specified task. 

Repeated application of the LM-GP approach across multiple robot tasks enables the collection of a dataset of high-fitness BT task plans. Each BT is paired with its corresponding inputs: the system message, environment information, and task description. This dataset can be used to fine-tune the base LLM to better align it with task-specific instructions, constraints, and desired task-planning outcomes. The fine-tuned LLM is expected to generate higher-fitness BTs for similar robot tasks and may also generalize to previously unseen tasks under zero-shot prompting, without examples provided in the prompt. When the generated BTs pass validation and achieve the desired high fitness, they can bypass the GP Evolution unit and be used for robot task execution, potentially improving planning efficiency and reducing the time required to generate task plans.

\subsection{Algorithmic Procedure}
\label{}

Algorithm \ref{alg:large-tre} outlines the procedure of the proposed LARGE-TRE framework, which consists of three main phases: (i) generation and filtering of the initial BT population (Lines 1–16), (ii) selection or evolution of a high-fitness BT (Lines 17–21), and (iii) collection of high-fitness BTs into a dataset and LLM fine-tuning (Lines 22–27).

In the first phase, the system message \textit{s}, environment information \textit{e}, and task description \textit{t} are provided to the LLM, which is prompted to generate \textit{n} candidate BTs. Each generated BT is first parsed into a sequence of BT nodes (Line 5). BTs with incorrect syntax or an invalid overall structure are discarded (Line 6). If a generated BT contains action or condition nodes that do not belong to the predefined node library \textit{L}, those nodes are removed while preserving the order of the remaining valid nodes (Line 7). Any BT that becomes empty after this step is also discarded (Line 8). These repair steps allow partially incorrect BTs to be corrected without requesting complete regeneration, potentially reducing the number of LLM calls and the associated computational cost.

\begin{algorithm}[!t]
\caption{BT task-plan generation for a single task}
\label{alg:large-tre}
\footnotesize
\algrenewcommand{\algorithmicindent}{0.8em}

\begin{algorithmic}[1]

\Require System message \(s\), environment information \(e\), task
    description \(t\). 
    
\Config BT node library \(L\), base LLM \(M_0\), current LLM \(M\)
    (initially \(M_0\), subsequently a fine-tuned model \(M_{\mathrm{FT}}\)),
    state-machine simulator \(\mathrm{Sim}\), GP parameters
    \(\Pi_{\mathrm{GP}}\) with generation limit \(G_{\max}\),
    fitness thresholds \(\Phi_{\min}<\Phi_{\mathrm{high}}\),
    initial population size \(P_{\mathrm{size}}\), \(n\) BTs per
    LLM request, request limit \(R_{\max}\), and dataset
    \(D_{\mathrm{BT}}\).

\Ensure Best BT \(\mathrm{BT}^{*}\), its fitness \(F(\mathrm{BT}^{*})\),
    updated dataset \(D_{\mathrm{BT}}\), and updated LLM \(M\),
    or failure if no acceptable BT is found.

\State \(P \gets \emptyset,\quad H \gets \emptyset,\quad r \gets 0\)

\While{\(\lvert P\rvert < P_{\mathrm{size}}\) \textbf{and}
       \(H = \emptyset\) \textbf{and} \(r < R_{\max}\)}
    \State \(O \gets \Call{GenerateBTs}{M,s,e,t,n},\quad r \gets r+1\)
    \ForAll{\(o \in O\)}
        \State \(\mathrm{BT} \gets \Call{ParseBT}{o}\)
        \State \textbf{if} \(\mathrm{BT}\) is malformed
               \textbf{then continue}
        \State \(\mathrm{BT} \gets
               \Call{RemoveUnknownNodes}{\mathrm{BT},L}\)
        \State \textbf{if} \(\mathrm{BT} = \emptyset\)
               \textbf{then continue}
        \State \(F(\mathrm{BT}) \gets
               \Call{EvaluateFitness}{\mathrm{BT},\mathrm{Sim}}\)
        \State \textbf{if} \(F(\mathrm{BT}) < \Phi_{\min}\)
               \textbf{then continue}
        \State \(P \gets P \cup \{\mathrm{BT}\}\)
        \State \textbf{if} \(F(\mathrm{BT}) \geq \Phi_{\mathrm{high}}\)
               \textbf{then} \(H \gets H \cup \{\mathrm{BT}\}\)
        \State \textbf{if} \(\lvert P\rvert = P_{\mathrm{size}}\)
               \textbf{then break}
    \EndFor
\EndWhile

\State \textbf{if} \(P = \emptyset\) \textbf{then return failure}

\If{\(H \neq \emptyset\)}
    \State \(\mathrm{BT}^{*} \gets
           \underset{\mathrm{BT}\in H}{\arg\max}\; F(\mathrm{BT})\)
\Else
    \State \(\mathrm{BT}^{*} \gets
           \Call{GPEvolve}{P,\mathrm{Sim},\Pi_{\mathrm{GP}},
                           \Phi_{\mathrm{high}}}\)
\EndIf

\If{\(F(\mathrm{BT}^{*}) \geq \Phi_{\mathrm{high}}\)}
    \State \(D_{\mathrm{BT}} \gets D_{\mathrm{BT}}
           \cup \{(s,e,t,\mathrm{BT}^{*})\}\)
\EndIf

\If{\(\Call{FineTuningCondition}{D_{\mathrm{BT}}}\)}
    \State \(M \gets \Call{FineTune}{M_0,D_{\mathrm{BT}}}\)
\EndIf

\State \Return \(\mathrm{BT}^{*},\ F(\mathrm{BT}^{*}),\
                  D_{\mathrm{BT}},\ M\)

\end{algorithmic}
\end{algorithm}

Each valid BT is then executed in the state-machine simulator and evaluated using the predefined fitness function \textit{F} (Line 9). BTs with fitness below the minimum acceptable threshold (\(F(\mathrm{BT}) < \Phi_{\min}\)) are discarded to limit the potential computational burden on GP evolution (Line 10). BTs that meet the minimum acceptable fitness threshold  (\(\Phi_{\min} \leq F(\mathrm{BT}) < \Phi_{\mathrm{high}}\)) are added to the population \textit{P} (Line 11). Those that also achieve the desired high fitness (\(F(\mathrm{BT}) \geq \Phi_{\mathrm{high}}\)) are additionally stored in the high-fitness set \textit{H} (Line 12). No further LLM requests are made once the population reaches the required size (\(\lvert P\rvert = P_{\mathrm{size}}\)), at least one high-fitness BT has been found (\(H \neq \emptyset\)), or the predefined maximum number of requests has been reached (\(r = R_{\max}\)) (Line 2). 

In the second phase, if the LLM has generated at least one high-fitness BT, the BT with the highest fitness in \(H\) is selected as the final task plan, and GP evolution is bypassed (Lines 17–18). Otherwise, the initial population \textit{P} is passed to the GP Evolution unit (Line 20). This unit applies crossover, mutation, and selection using the parameters \(\Pi_{\mathit{GP}}\) listed in Table I to produce successive generations of BTs. Each newly generated BT is evaluated in the state-machine simulator. Evolution continues until a BT satisfying \(F(\mathrm{BT}^{*}) \geq \Phi_{\mathrm{high}}\) is obtained or the maximum number of generations, \(G_{\max}\), is reached. The BT with the highest fitness found during this process is returned as \(\mathit{BT}^{*}\).

In the third phase, each selected BT satisfying \(F(\mathit{BT}^{*}) \geq \Phi_{\mathrm{high}}\) is added to the dataset \textit{D}\textsubscript{BT} together with its corresponding inputs (\textit{s}, \textit{e}, \textit{t}) (Lines 22–23). Once the required number of unique high-fitness BT samples has been collected, the dataset is used for supervised fine-tuning of the current LLM (Lines 25–26). The updated model \textit{M} is returned by the procedure and used for subsequent task requests (Line 28). Fine-tuning the LLM on a larger dataset covering a wider range of task scenarios may improve its ability to generate high-fitness BTs for both familiar and previously unseen tasks. When a generated BT passes validation and meets the high-fitness threshold, GP evolution is bypassed, potentially reducing the computational cost required for task planning. The GP Evolution unit remains available to improve BTs with acceptable fitness that falls below the desired high-fitness level. This is necessary for more complex tasks for which the fine-tuned LLM cannot directly generate a high-fitness BT.

\subsection{Dataset and Supervised Fine-Tuning}
\label{}

In LARGE-TRE, the GPT-4o LLM model \cite{c25}  is fine-tuned through the OpenAI API using the collected high-fitness BT dataset to improve subsequent task-plan generation. Each training example contains the system message, environment information, and task description as inputs, together with the corresponding high-fitness BT as the target output. Through supervised fine-tuning (SFT), the model is trained to generate the target BTs from these inputs. 
The dataset and training objective are formulated below.  

Let the collected dataset be defined as follows:
\begin{equation}
    D_{\mathit{BT}}
    = \left\{ (s_i, e_i, t_i, b_i) \right\}_{i=1}^{N},
    \label{eq:bt-dataset}
\end{equation}
where \(N\)  is the number of fine-tuning examples, and \(s_i\), \(e_i\), \(t_i\), and \(b_i\) denote the system message, environment information, task description, and corresponding high-fitness BT for the \(i\)-th example, respectively. 

In SFT, the training objective is commonly formulated as the minimization of the negative log-likelihood loss of the target sequence under the model distribution \cite{c46}. For the BT dataset \eqref{eq:bt-dataset}, this objective can be expressed as:
\begin{equation}
    \mathcal{L}_{\mathit{BT}}(\theta)
    = -\frac{1}{N} \sum_{i=1}^{N}
      \log p_{\theta}\!\left(b_i \mid s_i, e_i, t_i\right),
    \label{eq:bt-loss}
\end{equation}
where \(\theta\) denotes the model parameters and \(p_{\theta}(b_i \mid s_i, e_i, t_i)\) is the conditional probability assigned by the model to the target BT sequence \(b_i\).

Since the LLM generates outputs autoregressively, the conditional probability of each BT sequence can be factorized as: 
\begin{equation}
    p_{\theta}\!\left(b_i \mid s_i, e_i, t_i\right)
    = \prod_{j=1}^{T_i}
      p_{\theta}\!\left(b_{i,j} \mid b_{i,1:j-1}, s_i, e_i, t_i\right),
    \label{eq:bt-probability}
\end{equation}
where \(b_i\) denotes the complete token sequence representing the BT for example \(i\), \(b_{i,j}\) is the \(j\)-th  token in that sequence, \(b_{i,1:j-1}\) denotes the preceding tokens in the target BT sequence, and \(T_i\) is the total number of tokens in \(b_i\). During supervised training, the preceding tokens are taken from the target sequence. This objective encourages the model to reproduce the high-fitness BTs in the dataset.

In practice, updating all parameters of the pre-trained LLM is computationally expensive and time consuming \cite{c47}. Parameter-efficient fine-tuning methods address this by training a relatively small number of parameters while keeping most or all of the pre-trained parameters frozen \cite{c48,c49}. Under this setting, the parameters of the fine-tuned model can be expressed as: 
\begin{equation}
    \theta_{\mathit{FT}} = \theta_0 + \Delta\theta,
    \qquad
    \lVert \Delta\theta \rVert \ll \lVert \theta_0 \rVert,
    \label{eq:parameter-update}
\end{equation}
where \(\theta_0\) denotes the frozen pre-trained parameters, and \(\Delta\theta\) is the trainable parameter increment introduced during fine-tuning. The optimization is therefore performed over \(\Delta\theta\), rather than the full set of pre-trained parameters, as follows: 
\begin{equation}
    \Delta\theta^{*}
    = \operatorname{arg}\operatorname*{min}_{\Delta\theta}
      \mathcal{L}_{\mathit{BT}}\!\left(\theta_0 + \Delta\theta\right).
    \label{eq:optimal-update}
\end{equation}
The resulting effective parameters of the fine-tuned model are therefore:
\begin{equation}
    \theta_{\mathit{FT}} = \theta_0 + \Delta\theta^{*}.
    \label{eq:fine-tuned-parameters}
\end{equation}

The resulting fine-tuned LLM model is used within LARGE-TRE to generate candidate BT task plans, which undergo validation and fitness evaluation before execution or further refinement through genetic programming.

\subsection{Deployment and Iterative Model Updating}
\label{}

Once deployed, the fine-tuned LLM can generate high-fitness BT task plans more quickly than the base LLM for familiar tasks and can also generalize to previously unseen scenarios, including more complex tasks. When the generated BTs pass validation and meet the high-fitness threshold, they can be used for robot task execution without further refinement by the GP Evolution unit. Faster BT generation, combined with a reduced need for GP evolution, can significantly reduce computational time and energy consumption while maintaining accurate and high-quality task planning for robotic systems.

For highly complex tasks or those involving substantial uncertainties, the fine-tuned LLM may not directly generate BTs with the desired high fitness. In such cases, valid BTs that meet the minimum acceptable fitness threshold can serve as the initial population for the GP Evolution unit, which searches for higher-fitness solutions. The resulting high-fitness BTs are added to the existing dataset together with their corresponding inputs, and the expanded dataset is used for additional fine-tuning to produce an updated LLM for subsequent task requests.

Figure 3 summarizes the automated, iterative workflow of the proposed LARGE-TRE framework. The cycle comprises task-plan generation, evaluation, refinement when needed, data collection, model fine-tuning, and deployment of the updated model. Through this cycle, high-fitness task plans and their corresponding inputs are collected and reused to train updated models, supporting improvements in subsequent task planning. This closed-loop mechanism is a key feature of LARGE-TRE, enabling iterative model adaptation with the potential to improve planning efficiency and task-plan quality over successive updates.

\begin{figure}[pos=t]
    \centering
    \includegraphics[width=\columnwidth]{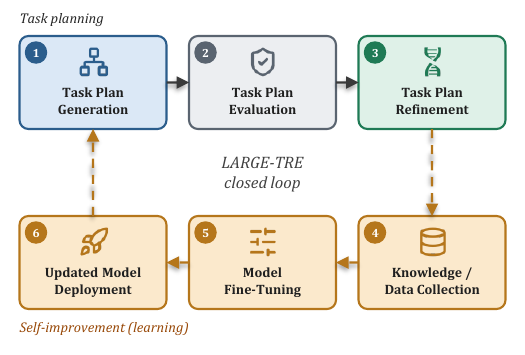}
    \vspace{-2em}
    \caption{Closed-loop self-improvement process of LARGE-TRE method.}
    \label{fig:closed-loop}
\end{figure}

\section{Experiments and Results}\label{sec:experiments}

\subsection{LARGE-TRE Framework Setup}
\label{}

\begin{figure}[pos=t]
    \centering
    \includegraphics[width=\columnwidth]{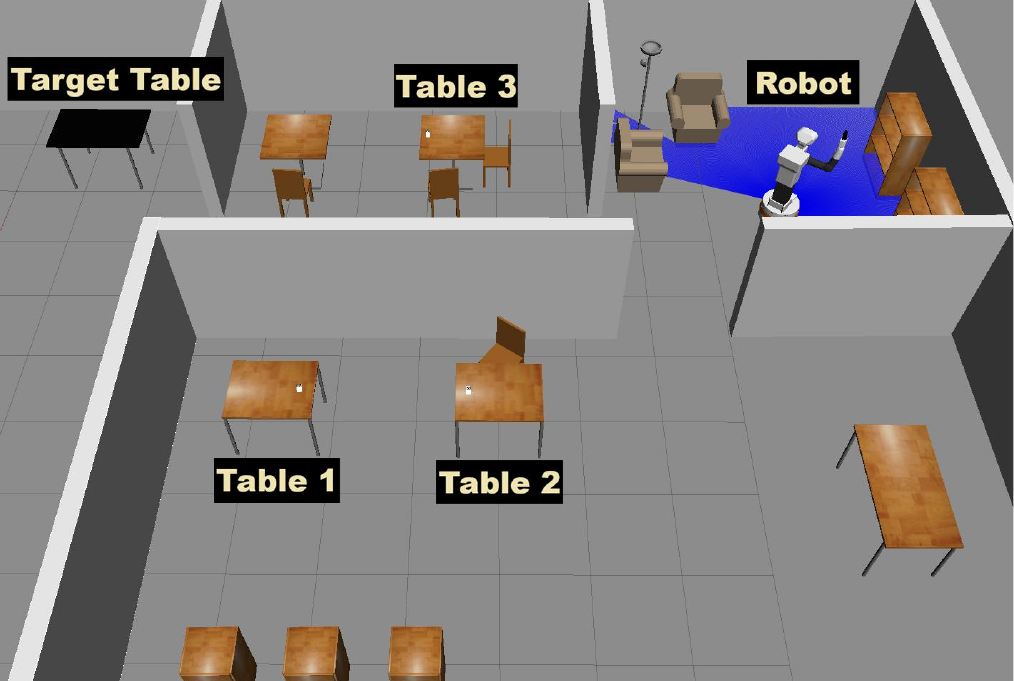}
    \vspace{-2em}
    \caption{Robot environment (from top perspective).}
    \label{fig:gazebo_env}
\end{figure}

To evaluate the developed LARGE-TRE framework, GPT-4o \cite{c25} model is employed as the base LLM, and a state-machine simulator is used to test and evaluate the BT-based task plans generated by the LLM and GP units. The robot states and state transitions in the state-machine simulator are configured to resemble those in the physical robot simulator. The experiment uses the same Tiago robot model \cite{c50} as in \cite{c6,c7} and a similar office environment. Figure~\ref{fig:gazebo_env} shows the simulated office environment, in which the robot is tested across different task scenarios. Within this environment, the robot can perform tasks using a range of action functions and condition checks. The available actions include localising (\texttt{Localise}), raising and lowering the head (\texttt{Head\_Up} and \texttt{Head\_Down}), tucking the arm (\texttt{Tuck\_Arm}), picking (\texttt{Pick\_Up}), placing (\texttt{Place}), and moving to a table (\texttt{Move\_To\_Table}), among others, with each action represented by its corresponding node. Condition checks include whether the robot is holding a cube (\texttt{Have\_Cube?}), whether a cube is placed (\texttt{Cube\_Placed?}), and whether the task is completed (\texttt{Task\_Done?}), among others.

\begin{table}[pos=t]
    \caption{GP settings used in simulations.}
    \label{tab:gp-parameters}
    \centering
    \begin{tabular*}{\columnwidth}{@{\extracolsep{\fill}}lc@{}}
        \hline
        \textbf{GP Parameters}    & \textbf{Values} \\ \hline
        Initial population size   & 30              \\
        Maximal generations & 8000            \\
        Mutation rate                 & 60\%            \\
        Crossover rate                & 40\%            \\
        Elitism proportion        & 10\%            \\
        Mutation: Mutating node   & 30\%            \\
        Mutation: Adding node     & 40\%            \\
        Mutation: Deleting node   & 30\%            \\
        Selection strategy        & Tournament      \\ \hline
    \end{tabular*}
\end{table}

At the initial stage, the BTs generated by the base LLM form the initial population and are passed to the GP Evolution unit. Table~\ref{tab:gp-parameters} lists the GP parameter settings adopted from~\cite{c6,c7}. The developed state-machine simulator executes each BT task plan and evaluates its fitness using the following function:
\begin{equation}
    F = R - \omega_s \lVert s_g - s \rVert^2
          - \omega_n N - \omega_t T - \omega_f P.
    \label{eq:fitness-function}
\end{equation}
Here, \(R\) is the task reward for picking up and placing the cube. The robot state \(s\) accounts for the distance between the robot and the cube, and \(s_g\) is the desired goal state. The number of nodes in the BT is denoted by \(N\), the task execution time by \(T\), and the task failure probability by \(P\).
The weights \(\omega_s\), \(\omega_n\), \(\omega_t\), and \(\omega_f\) are listed in Table~\ref{tab:fitness-parameters}, where the state-error
weight \(\omega_s\) comprises three components: \(\omega_{s1}\), \(\omega_{s2}\), and \(\omega_{s3}\).
The fitness function in~\eqref{eq:fitness-function} is similar to
those employed in~\cite{c6,c7,c8}, with the weighting coefficients
selected empirically following the approach in~\cite{c6,c7}.

\subsection{High-Level State-Machine Simulation}
\label{}

A series of simulations are conducted to evaluate the efficiency of the proposed LARGE-TRE framework. Its performance is also evaluated against the existing methods including the GP approach \cite{c6} and the integrated LLM and GP (LM-GP) approach \cite{c7,c8}. 

\textbf{Experiment 1: Comparison of LARGE-TRE, LM-GP, and GP.} In this experiment, BT task plans are generated for three robot task scenarios using LM-GP, GP, and the proposed LARGE-TRE framework. In Scenario 1, the robot is tasked with transferring a cube from one table to another. In Scenario 2, the robot is tasked with locating a cube among three specified tables and then transferring it to another table. In Scenario 3, the robot is tasked with collecting three cubes from three separate tables and placing them on another table.

\begin{figure*}[pos=t]
    \centering
    \includegraphics[width=0.9\textwidth]{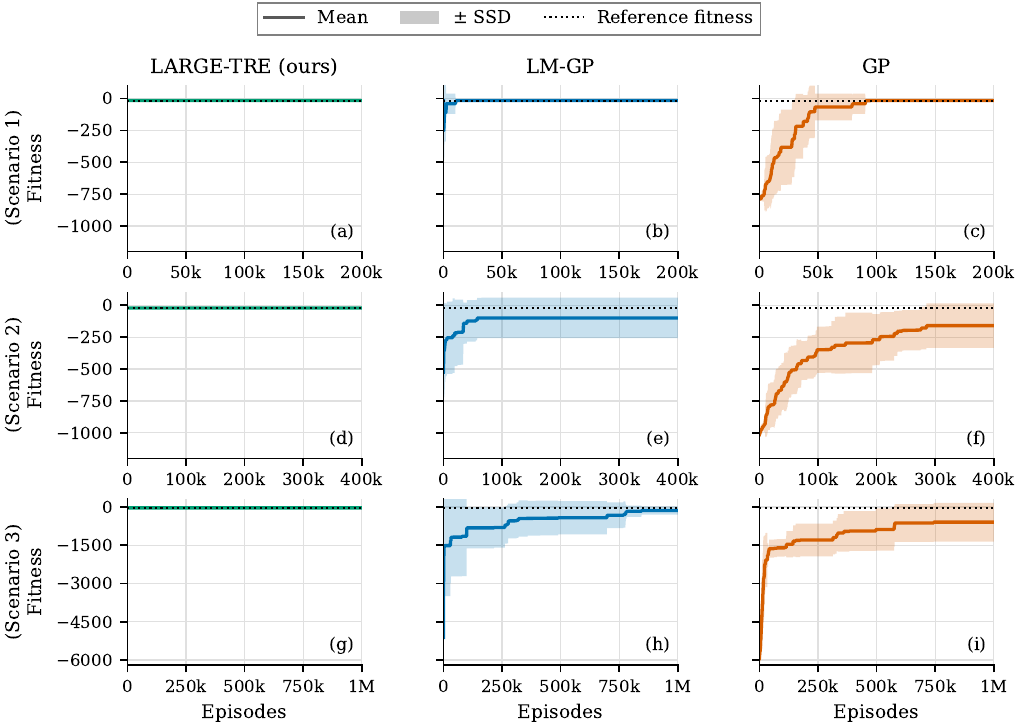}
    \caption{BTs generation with three different methods (Scenario 1, 2, and 3). The episode count represents the cumulative number of BTs generated since the start of each run. The dotted horizontal line indicates the reference fitness for each scenario, defined as the highest fitness observed across all BTs generated by the three methods over all simulation runs.}
    \label{fig:Three_scens_fitness_b}
\end{figure*}

For each scenario, 10 simulation runs are conducted using each method (LARGE-TRE, LM-GP, and GP) to generate BT task plans. These repeated runs provide a basis for statistically evaluating the efficiency of the proposed framework. Figure~\ref{fig:Three_scens_fitness_b} shows the fitness of the BTs generated by the three methods. 
As shown in Fig.~\ref{fig:Three_scens_fitness_b} (Scen-1), LARGE-TRE generates high-fitness BTs at the initial generation stage, whereas LM-GP and GP require more episodes to reach comparable fitness values. In Figs.~\ref{fig:Three_scens_fitness_b} (Scen-2) and \ref{fig:Three_scens_fitness_b} (Scen-3), LM-GP and GP require even more episodes to improve fitness and do not reach the reference fitness. In contrast, LARGE-TRE generates high-fitness BTs at the initial generation stage without requiring GP-based evolutionary refinement.

\begin{table}[width=\columnwidth,pos=t]
    \centering
    \caption{Fitness function parameters and their values.}
    \label{tab:fitness-parameters}
    \begin{tabular*}{\columnwidth}{@{\extracolsep{\fill}}lc@{}}
        \hline
        \textbf{Parameter}                       & \textbf{Value} \\
        \hline
        Reward for picking                       & 50  \\
        Reward for placing                       & 100 \\
        BT size (\(\omega_n\))                         & 0.5 \\
        Execution time (\(\omega_t\))                  & 0.1 \\
        Cube-to-goal distance (\(\omega_{s1}\))    & 10  \\
        Robot-to-cube distance (\(\omega_{s2}\))   & 2   \\
        Localization error (\(\omega_{s3}\))       & 1   \\
        Failure probability (\(\omega_f\))             & 0.0 \\
        \hline
    \end{tabular*}
\end{table}

\begin{table}[width=\columnwidth,pos=t]
    \centering
    \caption{Comparative performance of GP, LM-GP, and LARGE-TRE
             across three robot task scenarios. }
    \label{tab:performance-comparison}
    \small
    \setlength{\tabcolsep}{2pt}

\begin{tabular*}{\columnwidth}{@{\extracolsep{\fill}}lllll@{}}
    \hline
    \textbf{Method}
    & \shortstack[l]{\textbf{Initial}\\\textbf{population}}
    & \shortstack[l]{\textbf{BT}\\\textbf{episodes}}
    & \shortstack[l]{\textbf{Conv.}\\\textbf{time (s)}}
    & \shortstack[l]{\textbf{Final BT}\\\textbf{fitness}} \\
    \hline

        \rowcolor[gray]{0.85}
        \multicolumn{5}{c}{\textbf{Scenario 1}} \\
        \hline
        GP        & 30 & 110K & 75.56 & \ensuremath{-}15.71 \\
        LM-GP     & 30 &  27K & 28.68 & \ensuremath{-}15.48 \\
        LARGE-TRE & 30 &   30 &  7.62 & \ensuremath{-}15.00 \\
        LARGE-TRE & 10 &   10 &  2.55 & \ensuremath{-}15.00 \\
        \hline

        \rowcolor[gray]{0.85}
        \multicolumn{5}{c}{\textbf{Scenario 2}} \\
        \hline
        GP        & 30 & 315K & 323.12 & \ensuremath{-}159.40 \\
        LM-GP     & 30 & 167K & 120.70 & \ensuremath{-}99.12  \\
        LARGE-TRE & 30 &   30 &  10.16 & \ensuremath{-}20.52  \\
        LARGE-TRE & 10 &   10 &   3.47 & \ensuremath{-}20.52  \\
        \hline

        \rowcolor[gray]{0.85}
        \multicolumn{5}{c}{\textbf{Scenario 3}} \\
        \hline
        GP        & 30 & 860K & 470.20 & \ensuremath{-}596.12 \\
        LM-GP     & 30 & 950K & 440.70 & \ensuremath{-}137.77 \\
        LARGE-TRE & 30 &   30 &   9.90 & \ensuremath{-}35.01  \\
        LARGE-TRE & 10 &   10 &   3.15 & \ensuremath{-}35.02  \\
        \hline
    \end{tabular*}
\end{table}


\begin{figure}[pos=t]
    \centering
    \includegraphics[width=\columnwidth]{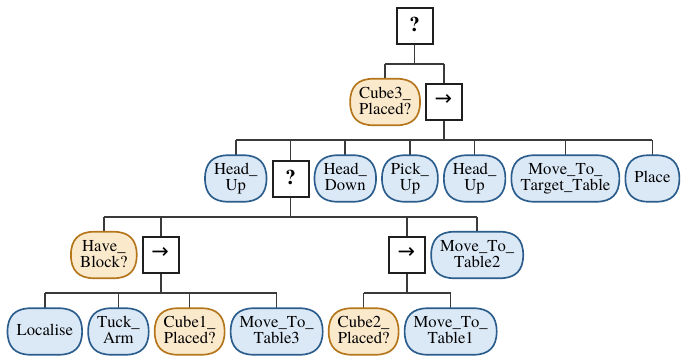}
    \vspace{-1em}
    \caption{LARGE-TRE generated high-fitness BT (Scenario-3).}
    \label{fig:bt_scen-3}
\end{figure}

LARGE-TRE uses a fine-tuned LLM in this experiment. The fine-tuning dataset comprises 59 high-fitness BT samples and their corresponding inputs, collected by running the framework on Scenarios 1 and 2 using the base LLM and the GP Evolution module. Following fine-tuning, LARGE-TRE generates high-fitness BTs for these two scenarios at the initial generation stage.  
The results in Fig.~\ref{fig:Three_scens_fitness_b} (Scen-3) also suggest that the fine-tuned LLM can generalise to a more complex scenario that is not included in the fine-tuning dataset. In this scenario, LM-GP and GP initially generate BTs with low fitness values and require a substantial number of episodes to improve performance. In contrast, LARGE-TRE generates BTs that achieve the reference fitness at the initial generation stage.

The three methods are further compared using the metrics reported for each scenario in Table~\ref{tab:performance-comparison}. The number of BT episodes denotes the mean number of BTs generated before each method attains its highest fitness within a run. The convergence time is the mean elapsed time required to reach that fitness, while the final BT fitness indicates the highest fitness attained. GP and LM-GP are evaluated with an initial population size of 30, whereas LARGE-TRE is evaluated with initial population sizes of both 30 and 10.

As shown in Table~\ref{tab:performance-comparison}, LARGE-TRE achieves higher final fitness values than both baseline methods across all three scenarios. It requires only 10 or 30 BT generations, corresponding to the initial population size, with average convergence times ranging from 2.55 to 10.16 seconds. In comparison, GP and LM-GP require between 27K and 950K BT generations, with average convergence times ranging from 28.68 to 470.20 seconds. Despite spending considerably more time generating improved task plans, both baseline methods attain lower final fitness values than LARGE-TRE.

Reducing the initial population size of LARGE-TRE from 30 to 10 further reduces the number of BT episodes and the convergence time while maintaining nearly identical final fitness values across all three scenarios. These results suggest that a smaller initial population can reduce computational effort and time without substantially affecting solution quality in the evaluated scenarios. Figure~\ref{fig:bt_scen-3} shows an example of a BT generated by LARGE-TRE that achieves the highest observed fitness in Scenario 3.

\begin{figure*}[pos=t]
    \centering
    \includegraphics[width=0.9\textwidth]{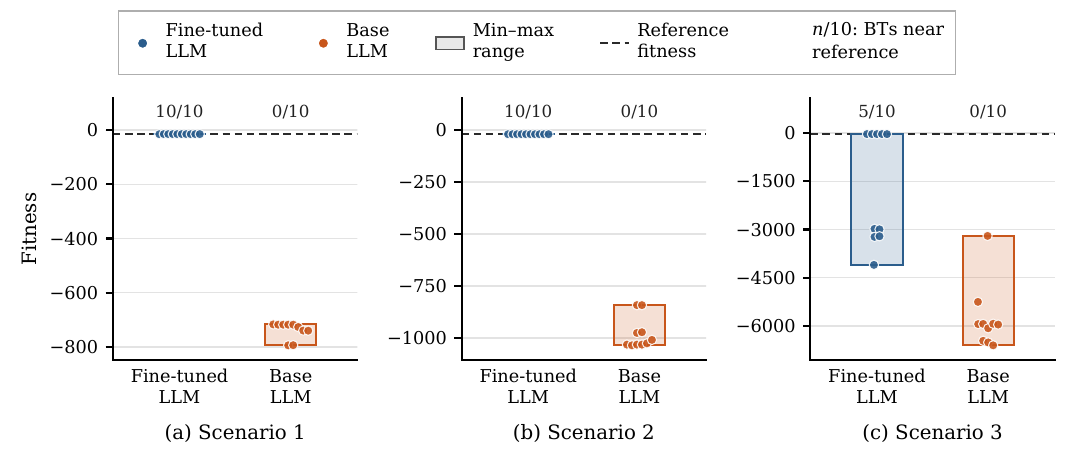}
    \vspace{-1em}
    \caption{Fitness comparison of BTs generated by the fine-tuned and base
         LLMs for (a) Scenario~1, (b) Scenario~2, and (c) Scenario~3.}
    \label{fig:init_pop_fitness}
\end{figure*}

\textbf{Experiment 2: LLM fine-tuning.} To compare the performance of the fine-tuned and base LLMs, each model generates 10 BTs for each of the three task scenarios. The generated BTs are then evaluated using the state-machine simulator and the fitness function defined in~\eqref{eq:fitness-function}.

Figures~\ref{fig:init_pop_fitness}(a) and~\ref{fig:init_pop_fitness}(b) show that all 10 BTs generated by the fine-tuned LLM achieve fitness values near the reference fitness in Scenarios 1 and 2, whereas the base LLM produces BTs with considerably lower fitness values. This result is expected, as the fine-tuning dataset comprises samples collected from simulation runs for these two scenarios.
Figure~\ref{fig:init_pop_fitness}(c) depicts the fitness values of the BTs generated for Scenario 3. 
Although the fine-tuning dataset does not include any BT samples from Scenario 3, approximately 50\% of the BTs generated for this scenario achieve fitness values near the reference fitness. As discussed in Experiment 1, this finding suggests that the model can generalise beyond its training scenarios, supporting its potential for planning more complex and unseen tasks. In Scenarios 1 and 2, all generated BTs achieve fitness values near the reference fitness, demonstrating consistent robust performance on the scenarios used for fine-tuning. Overall, the fine-tuned LLM generates high-fitness BTs across all three simulated scenarios.

\begin{figure}[pos=t]
    \centering
    \includegraphics[width=\columnwidth]{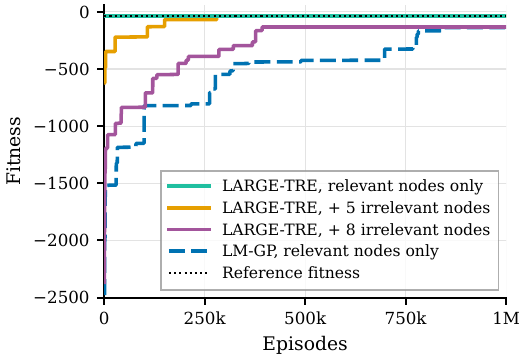}
    \vspace{-1em}
    \caption{LARGE-TRE performance using FT-M1 model with additional irrelevant action nodes in Scenario 3.}
    \label{fig:irrelevant_nodes_ftm14}
\end{figure}

\textbf{Experiment 3: Robustness of LARGE-TRE under irrelevant action nodes.} This experiment evaluates the robustness of LARGE-TRE when irrelevant action nodes are included in the robot’s function library. In practical applications, robots may have access to many skills or built-in functions, but only a subset may be relevant to a particular task. The task planner should therefore select the appropriate functions to complete the task efficiently.

To simulate this setting, five and eight irrelevant functions are added to the robot’s function library in separate tests, and LARGE-TRE is evaluated on Scenario 3. The fine-tuned LLM used in this experiment, referred to as FT-M1, is trained using a dataset that does not include these additional functions.  Figure~\ref{fig:irrelevant_nodes_ftm14} compares the performance of LARGE-TRE with these additional irrelevant functions against that of LM-GP using only relevant nodes.

With irrelevant functions available, LARGE-TRE initially generates lower-fitness BTs, but their fitness improves over subsequent episodes. Even with eight additional irrelevant functions, LARGE-TRE reaches a fitness level comparable to that of LM-GP using only relevant nodes in fewer episodes. These results suggest that LARGE-TRE can generate effective task plans even when the available function library includes actions irrelevant to the task.

\begin{figure}[pos=t]
    \centering
    \includegraphics[width=1\columnwidth]{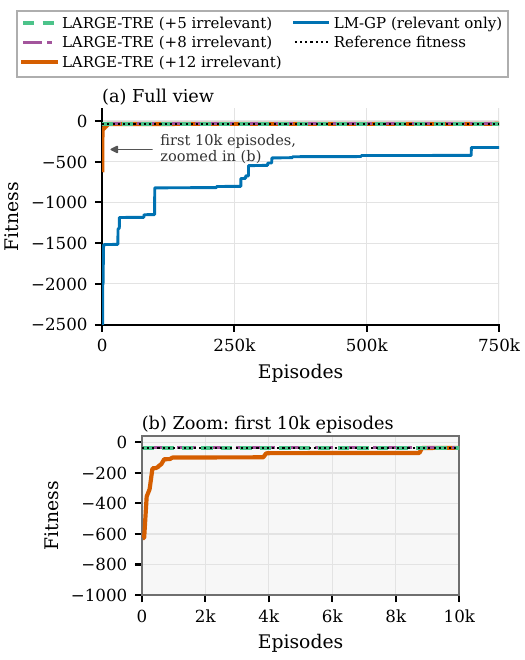}
    \vspace{-1em}
    \caption{LARGE-TRE performance using FT-M2 model with additional irrelevant action nodes: (a) full view and (b) enlarged view of the first 10K episodes.
}
    \label{fig:irrelevant_nodes_ftm2}
\end{figure}

To improve the robustness of LARGE-TRE to irrelevant function nodes, the LLM is fine-tuned using an updated dataset comprising the original 59 BT samples and 21 additional high-fitness BT samples, together with their corresponding inputs. The 21 additional samples include five irrelevant node functions, exposing the model to irrelevant functions during fine-tuning. The resulting model, referred to as FT-M2, is then evaluated with five, eight, and twelve irrelevant functions in the robot’s function library. As shown in Fig.~\ref{fig:irrelevant_nodes_ftm2}, LARGE-TRE using FT-M2 generates BTs with fitness values close to the reference fitness within the first 10,000 episodes under all three conditions.

These results suggest that the robustness of LARGE-TRE can be improved by collecting high-fitness BTs under new conditions and using them for further fine-tuning. Although the additional training samples include only five irrelevant functions, FT-M2 also performs well with eight and twelve irrelevant functions, indicating its ability to handle more irrelevant functions than are included during fine-tuning.

\begin{table}[width=\columnwidth,pos=t]
    \centering
    \caption{Failure probabilities under stochastic conditions.}
    \label{tab:failure-probabilities}

    \setlength{\tabcolsep}{2.5pt}
    \begin{tabular*}{\columnwidth}
        {@{\extracolsep{\fill}}>{\raggedright\arraybackslash}p{0.4\columnwidth}lcc@{}}
        \hline
        \textbf{Probability Type}
            & \textbf{Con.~1} & \textbf{Con.~2} & \textbf{Con.~3} \\
        \hline
        Failed localization                    & 0    & 0.2  & 0.3 \\
        Failed picking                         & 0    & 0.2  & 0.4 \\
        Failed placing                         & 0    & 0.1  & 0.2 \\
        Loss of the cube                       & 0.05 & 0.05 & 0.1 \\
        Loss of localization during navigation & 0.1  & 0.1  & 0.2 \\
        \hline
    \end{tabular*}
\end{table}

\begin{figure}[pos=t]
    \centering
    \includegraphics[width=\columnwidth]{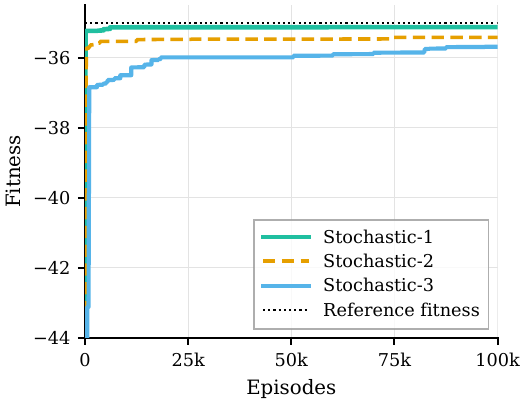}
    \vspace{-1em}
    \caption{BTs evolutions using LARGE-TRE method in stochastic conditions (Scenario-3).}
    \label{fig:stoch_cond}
\end{figure}

\textbf{Experiment 4: Robustness of LARGE-TRE under uncertainty.} To evaluate the robustness of LARGE-TRE under uncertainty, simulations are conducted with specified probabilities of robot action failures and state losses. The three stochastic conditions in Scenario 3 use the failure-probability settings reported in \cite{c6,c7}, as summarised in Table~\ref{tab:failure-probabilities}. Under each condition, LARGE-TRE generates an initial population of 10 BTs, which are then evolved using the GP unit.

Figure~\ref{fig:stoch_cond} shows the fitness evolution under these conditions. In all three cases, fitness improves towards the reference fitness, although higher failure probabilities result in slightly lower final fitness values. Under Stochastic Condition 3, which has the highest failure probabilities, LARGE-TRE initially generates lower-fitness BTs and requires more episodes to approach the reference fitness. Nevertheless, the final fitness remains close to the reference, indicating that LARGE-TRE can generate high-fitness task plans under the tested levels of uncertainty.

\begin{figure}[pos=t]
    \centering
    \includegraphics[width=\columnwidth]{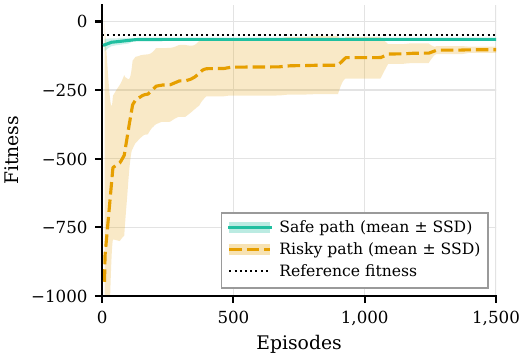}
    \vspace{-1em}
    \caption{Safe and Risky path (Scenario-3).}
    \label{fig:safe_and_risky1}
\end{figure}

\textbf{Experiment 5: Performance of LARGE-TRE under navigation risks.} This experiment investigates how adding safe-navigation alternatives to the function library affects the performance of LARGE-TRE when risky navigation actions are penalized. In this experiment, Scenario 3 is simulated under two modes: Risky Path and Safe Path. In Risky Path mode, the robot has access only to ordinary navigation nodes, such as \texttt{Move\_To\_Table}. These actions are subject to cube drops and localisation loss during movement, with probabilities of 0.2 and 0.4, respectively.  In Safe Path mode, four additional safe navigation nodes, such as \texttt{Move\_To\_Table\_Safe}, are included in the function library alongside the ordinary ones. These safe nodes enable the robot to avoid movement-related failures at the cost of an additional 15 m of travel per movement, and therefore a longer execution time. In this mode, the fine-tuned LLM is also prompted to consider safe actions when generating BTs. To penalise unreliable behaviour, the failure-probability weight \(\omega_f\) in ~\eqref{eq:fitness-function} is set to 150. Ten simulation runs are conducted for each mode, with an initial population of 10 BTs.

\begin{figure}[pos=t]
    \centering
    \includegraphics[width=\columnwidth]{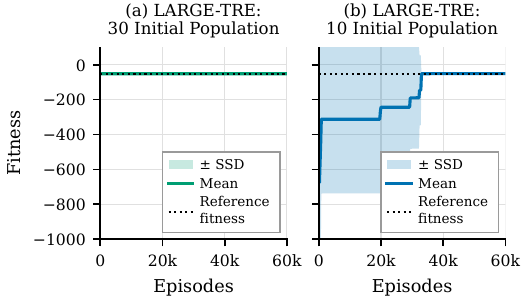}
    \caption{BTs generation with LARGE-TRE method (Scenario-4).}
    \label{fig:scen_4_fitness}
\end{figure}

\begin{figure}[pos=t]
    \centering
    \includegraphics[width=\columnwidth]{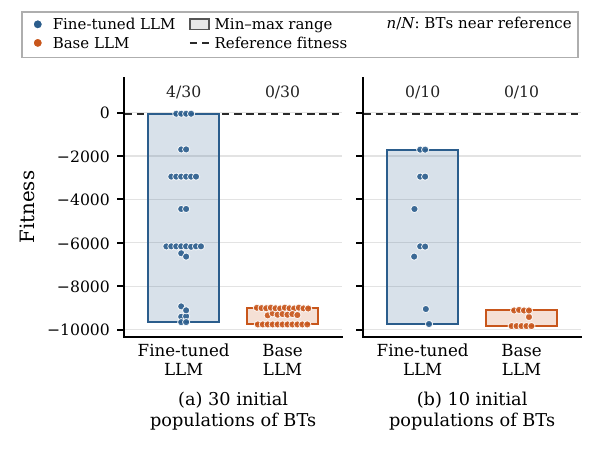}
    \caption{Fitness comparison of initial population BTs generated by fine-tuned and base LLM (Scenario-4).}
    \label{fig:init_pop_fitness_scen4}
\end{figure}

As shown in Fig.~\ref{fig:safe_and_risky1}, Safe Path mode produces an initial population with relatively high fitness. The mean fitness converges to approximately \(-65\) within about 130 episodes, with little variation across runs. In contrast, Risky Path mode initially produces a mean fitness below \(-850\), with substantial variation across runs, as cube drops and localisation losses frequently interrupt task execution. The fitness improves gradually and reaches approximately \(-100\) fitness value after about 1300 episodes but remains lower than that achieved in Safe Path mode. Part of this gap is a direct consequence of the fitness design: each risky movement incurs a fixed penalty, whereas a safe movement increases the task execution time. The results suggest that providing safe-navigation alternatives and encouraging their use can support earlier stabilisation and more consistent fitness under this objective. The observed advantage reflects the combined effects of the expanded action library and the prompting that encourages safe actions.

\textbf{Experiment 6: Performance of LARGE-TRE for complex tasks.} LARGE-TRE is evaluated on a more complex task, Scenario 4, in which the robot is required to collect four cubes from four separate tables and place them on a common target table. Simulations are conducted with initial population sizes of 30 and 10 BTs.

As shown in Fig.~\ref{fig:scen_4_fitness}, the initial population of 30 candidates contains BTs with fitness values near the reference fitness. With 10 initial candidates, further GP evolution is needed. Fitness improves gradually and reaches the reference level after approximately 33K episodes. These results suggest that a larger initial population can help LARGE-TRE find high-fitness task plans
earlier and reduce the need for further GP evolution in this scenario.

Figure~\ref{fig:init_pop_fitness_scen4} shows the fitness of the initial BT candidates generated by the fine-tuned and base LLMs for Scenario 4. Four of the 30 candidates generated by the fine-tuned LLM achieve fitness values near the reference fitness, whereas none of its 10 candidates in the smaller population reaches this level. These results suggest that generating more initial candidates can increase the chance of obtaining a high-fitness task plan. However, even with only 10 candidates, the fine-tuned LLM generates several BTs with substantially higher fitness values than those produced by the base LLM.

\begin{figure}[pos=t]
    \centering
    \includegraphics[width=\columnwidth]{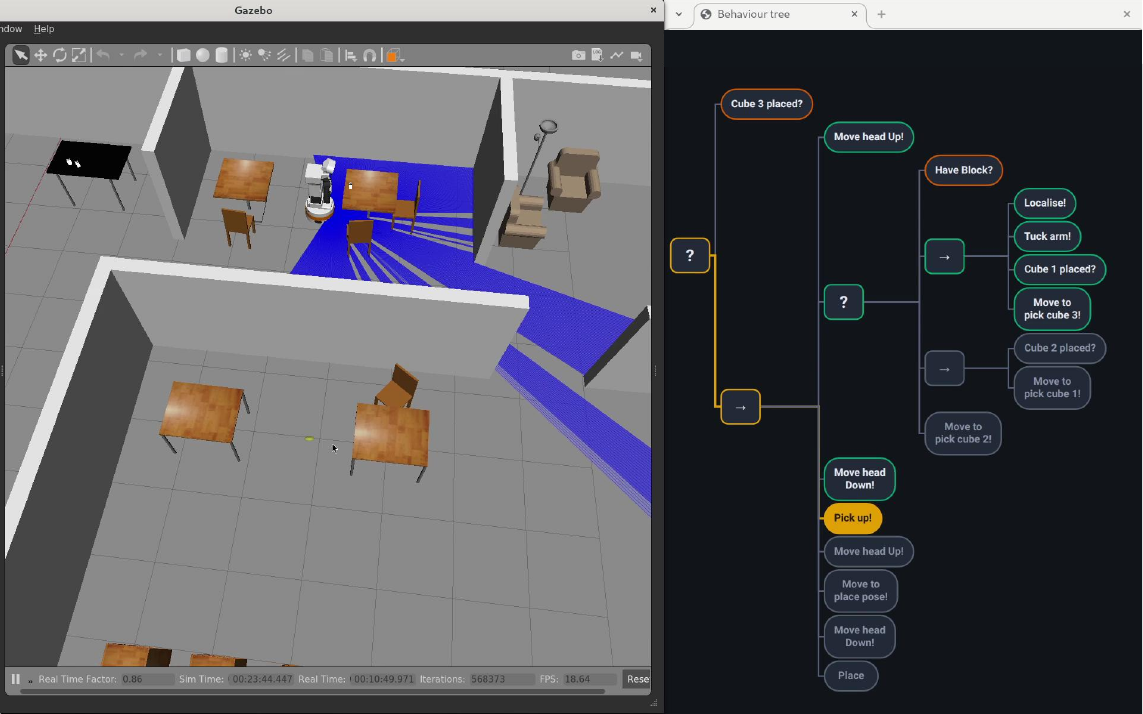}
    \vspace{-1em}
    \caption{Gazebo simulation environment to test BT-based robot task plan.
    The left panel shows the robot attempting to pick up the third cube
from a table in the simulated office. The right panel shows the
corresponding behavior tree with the pick-up action node highlighted.}
    \label{fig:Gazebo_sim_interface}
\end{figure}


\begin{figure}[pos=t]
    \centering
    \includegraphics[width=0.95\columnwidth]{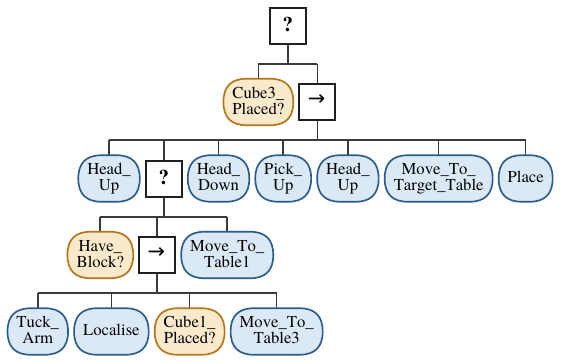}
    \caption{LM-GP generated BT with fitness -368.8 
    (Scenario-3).}
    \label{fig:bt_scenario3_lm-g}
\end{figure}

\subsection{BT Evaluation in Physics-Based Simulation}
\label{}
To complement the state-machine experiments, additional simulations are conducted to evaluate the execution of BT task plans by the Tiago robot in a physics-based environment using Gazebo and ROS (Robot Operating System). Figure~\ref{fig:Gazebo_sim_interface} shows the simulation program interface. The left panel displays the robot executing its task in the office environment, while the right panel shows the corresponding BT task plan. The BT is displayed vertically for clarity.

\begin{figure}[pos=t]
    \centering
    \includegraphics[width=\columnwidth]{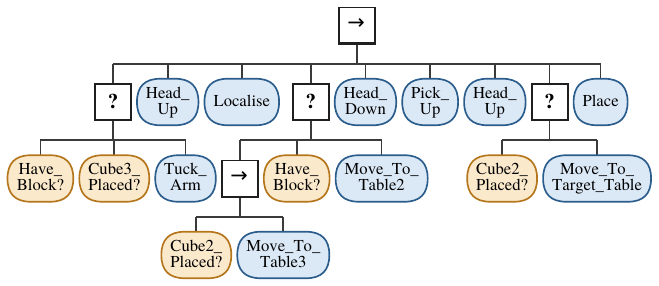}
    \caption{GP generated BT with fitness -655.6 
    (Scenario-3).}
    \label{fig:bt_scenario3_gp}
\end{figure}

Task plans generated by GP, LM-GP, and LARGE-TRE for Scenario 3 are executed and compared in Gazebo simulation. As discussed in Experiment 1, these methods produce BTs with different final fitness values. Based on those results, one BT with a fitness value close to the mean final fitness of each method is selected for evaluation. The selected BTs have state-machine fitness values of  \(-35.0\), \(-368.8\), and \(-655.6\) for LARGE-TRE, LM-GP, and GP, respectively. The LARGE-TRE generated BT is shown in Fig.~\ref{fig:bt_scen-3}, while the LM-GP and GP produced BTs are shown in Figs.~\ref{fig:bt_scenario3_lm-g} and~\ref{fig:bt_scenario3_gp}, respectively. Each selected task plan is executed in Gazebo, and its execution is recorded as a video for reference. Table~\ref{tab:gazebo-execution-outcomes} summarises the main observations and execution outcomes.

Videos of the selected BT task plans being executed in Gazebo are available at \url{https://youtu.be/mSuIKWcOfwk?si=JFZfLVX5WPXOnccr}. The Gazebo evaluation also shows that the task plan generated by LARGE-TRE successfully completes Scenario 3, supporting the effectiveness of this plan in a physics-based environment.

\begin{table}[width=\columnwidth,pos=t]
    \centering
    \caption{Task execution outcomes of the selected BTs in Gazebo.}
    \label{tab:gazebo-execution-outcomes}

    \small
    \setlength{\tabcolsep}{2pt}
    \renewcommand{\arraystretch}{1.1}

    \begin{tabular*}{\columnwidth}
        {@{\extracolsep{\fill}}llp{0.29\columnwidth}p{0.34\columnwidth}@{}}
        \hline
        \textbf{Method}
        & \textbf{Fitness}
        & \raggedright\textbf{Recorded outcome}
        & \raggedright\textbf{BT structure review}\tabularnewline
        \hline

        \begin{tabular}[t]{@{}l@{}}LARGE-\\TRE\end{tabular}
        & \ensuremath{-}35.0
        & \raggedright The robot successfully collects all three cubes and places them on the target table. 
        & \raggedright The task plan includes all required action nodes. 
        \tabularnewline[4pt]
        \hline

        LM-GP
        & \ensuremath{-}368.8
        & \raggedright The robot collects two cubes and places them on the target table. 
        It does not pick up the third cube.
        & \raggedright Some required action nodes are missing, particularly the 
          \texttt{Move\_\allowbreak To\_\allowbreak Table2} action node
          and  \texttt{Cube2\_\allowbreak Placed?} condition node.
        \tabularnewline[4pt]
        \hline

        GP
        & \ensuremath{-}655.6
        & \raggedright The robot places the first cube on the target table. 
        It picks up the second cube but returns it to its initial table instead of target table. 
        It does not pick up the third cube.
        & \raggedright Some required action nodes are missing, including 
          \texttt{Move\_\allowbreak To\_\allowbreak Table1}.
          The arrangement of \texttt{Cube2\_\allowbreak Placed?}
          and \texttt{Move\_\allowbreak To\_\allowbreak Target\_\allowbreak Table}
          within a fallback causes the robot to skip navigation
          to the target table before placement.
        \tabularnewline
        \hline
    \end{tabular*}
\end{table}


Overall, LARGE-TRE achieves higher BT fitness values and shorter convergence times than GP and LM-GP in all scenarios tested and compared. Further experiments demonstrate its ability to generate high-fitness plans for more complex tasks and under the tested conditions involving irrelevant node functions and action uncertainties. The Gazebo evaluation also shows that the selected LARGE-TRE plan successfully completed Scenario 3, supporting the effectiveness of the generated plan in a physics-based environment.

\section{Discussion}\label{sec:discussion}

The results of Experiment 1 suggest that a key strength of LARGE-TRE is its ability to generate high-quality BTs during initial population generation. In Scenarios 1--3, the fine-tuned LLM generates BTs that already achieve the reference fitness at the initial population generation stage, so GP evolution is not required. In Scenario 4 (Experiment 6), however, GP evolution is needed to reach the reference fitness when the initial population does not contain a high-fitness BT. In LARGE-TRE, the GP Evolution unit therefore shifts from being the primary search mechanism to a refinement stage, used only when the LLM cannot directly generate a high-fitness task plan.

The convergence times reported for LARGE-TRE (2.55--10.16 s) should be interpreted with the costs of data collection and fine-tuning in mind. These steps are not included in the reported times because they are performed only once. The fine-tuned model can then be reused for subsequent task requests, so this one-time cost is spread across tasks.

The results also indicate that the initial population size involves a trade-off. In Scenarios 1--3, populations of 10 and 30 lead to nearly identical final fitness values, with a lower computational cost for the smaller population. In Scenario 4, however, the larger population is more likely to contain a high-fitness BT. The population size could therefore be selected according to the expected complexity of the task.

The fine-tuning dataset is collected from repeated state-machine simulations of Scenarios 1 and 2. Although these simulations produce a large number of high-fitness BTs, many are repetitions of the same solutions, and only about 30 unique high-fitness BTs are obtained for each scenario. Duplicate BTs are therefore excluded, resulting in a dataset of 59 samples. Since larger and more diverse datasets can improve the robustness of fine-tuned LLMs, collecting high-fitness BTs from a wider range of tasks and conditions is expected to further improve the performance of LARGE-TRE.

Two fine-tuned models (LLMs) are used in this study. FT-M1 is trained on the original 59 samples, while FT-M2 is trained on an extended dataset of 80 samples, which includes 21 additional samples containing irrelevant action nodes. In both cases, the base model is fine-tuned on the full dataset, rather than further fine-tuning the previously fine-tuned model using only the new samples. An alternative is incremental fine-tuning, in which an existing fine-tuned model is updated with newly collected data. This approach may reduce training costs as the dataset grows, but it may affect performance on previously learned tasks. Comparing these two strategies is an interesting direction for future work.

Finally, GPT-4o is used in this study and fine-tuned through the OpenAI API. Depending on the requirements of a particular robotic system, such as offline operation, data privacy, or limited computational resources, other LLMs may be more suitable, particularly smaller open-weight models that can run locally. Investigating how such models perform within LARGE-TRE is another promising direction for future research.

\section{Conclusion}\label{sec:conclusion}
This paper presents LARGE-TRE, a framework that combines LLM and GP to generate BT–based robot task plans. The framework automates task plan evaluation and refinement, collects high-quality task plans for training, and uses the trained model to generate task plans for new scenarios. This process reduces the need for manual data collection and supports improved task-planning performance.
Simulation results show that LARGE-TRE generates higher-fitness task plans in substantially less time than the baseline methods. It also generalises to more complex, previously unseen task scenarios. The framework performs reliably under action uncertainties, in the presence of irrelevant action nodes, and under risky navigation conditions. The generated plans are also successfully validated in a physics-based simulation. These findings demonstrate the potential of LARGE-TRE to support efficient and reliable robot task planning with reduced human intervention.
To further evaluate and improve the proposed framework, possible directions include assessing LARGE-TRE across a wider range of tasks and environments, evaluating its performance on physical robots, and exploring the use of smaller, locally deployed LLMs.

\section*{CRediT authorship contribution statement}
\textbf{Azizjon Kobilov:} Conceptualization, Methodology, Investigation, Software, Validation, Formal Analysis, Writing -- Original Draft.
\textbf{Peizhuo Yu:} Software, Validation.
\textbf{Jianglin Lan:} Project Administration, Supervision, Writing -- Review \& Editing.

\section*{Declaration of competing interest}
The authors declare that they have no known competing financial interests or personal relationships that could have appeared to influence the work reported in this paper.

\section*{Data availability}
Data will be made available on request.









\printcredits

\bibliographystyle{elsarticle-num}




\end{document}